\documentclass[11pt,a4paper]{article}
\usepackage[T1]{fontenc}
\usepackage[utf8]{inputenc}
\usepackage{lmodern}
\usepackage[margin=1in]{geometry}
\usepackage{amsmath,amssymb}
\usepackage{graphicx,booktabs,tabularx,array}
\usepackage[super,sort&compress]{natbib}
\setcitestyle{super,comma}
\usepackage{xcolor}
\usepackage[hidelinks]{hyperref}
\usepackage{microtype,caption,setspace,enumitem}
\setlist[itemize]{noitemsep,topsep=3pt}
\newcommand{\figplaceholder}[2]{%
  \IfFileExists{figures/figure#1.pdf}{%
    \includegraphics[width=\linewidth,height=0.63\textheight,keepaspectratio]{figures/figure#1.pdf}%
  }{%
    \fbox{\begin{minipage}[c][3cm][c]{0.92\linewidth}\centering
    \textbf{Figure #1 (placeholder)}\\[0.5em]
    #2\\[0.5em]
    \texttt{figures/figure#1.pdf}
    \end{minipage}}%
  }%
}
\begin{document}
\begin{center}
{\large\bfseries Research Article\par}
\vspace{0.6em}
{\LARGE\bfseries Accurate imputations can yield biased statistical estimates\par}
\vspace{0.9em}
{\large Roy Seo\textsuperscript{1}, Minseo Kim\textsuperscript{2}, Eun-Sol Kim\textsuperscript{2,3,\ensuremath{\dagger}}, for the Alzheimer\textquotesingle s Disease Neuroimaging Initiative\textsuperscript{*}\par}
\vspace{0.65em}
\small
\textsuperscript{1}Krembil Centre for Neuroinformatics, Centre for Addiction and Mental Health, 250 College Street, Toronto, Ontario, Canada\par
\textsuperscript{2}Department of Computer Science, Hanyang University, 222 Wangsimni-ro, Seongdong-gu, Seoul 04763, Republic of Korea\par
\textsuperscript{3}Department of Artificial Intelligence Application, Hanyang University, 222 Wangsimni-ro, Seongdong-gu, Seoul 04763, Republic of Korea\par
\vspace{0.5em}
\textsuperscript{\ensuremath{\dagger}}Correspondence: Eun-Sol Kim (\href{mailto:eunsolkim@hanyang.ac.kr}{eunsolkim@hanyang.ac.kr})\par
\textsuperscript{*}ADNI investigators contributed to ADNI design and implementation and/or provided data but did not participate in the analysis or writing of this report. Investigator list: \url{https://adni.loni.usc.edu/wp-content/uploads/how_to_apply/ADNI_Acknowledgement_List.pdf}.\par \textbf{Lead contact:} Eun-Sol Kim\par
\textbf{Author emails:} \href{mailto:roy.seo@camh.ca}{roy.seo@camh.ca}; \href{mailto:simon1011@hanyang.ac.kr}{simon1011@hanyang.ac.kr}\par
\end{center}

\section*{The bigger picture}
Missing values are ubiquitous across scientific disciplines. Researchers often reconstruct missing entries before analyzing the completed data, but the method with the lowest pointwise reconstruction error is not necessarily the one that best preserves scientific estimates. Using cognitive assessment data as a case study, we show that imputation rankings change according to whether the evaluation rewards pointwise accuracy or distributional fidelity. We also show that changing the order of aggregation and analysis for identical generated samples can reverse the direction of effect-size bias. These results emphasize that data completion and downstream analysis are inseparable components of statistical estimation. Evaluation protocols for generative imputation should therefore be designed around the quantities researchers ultimately wish to estimate.

\section*{Highlights}
\begin{itemize}
\item Imputation rankings depend on the evaluation objective
\item Marginal distributional fidelity does not guarantee subgroup fidelity
\item Averaging generative imputations can reverse effect-size bias
\item Imputation evaluation should match the intended scientific estimand
\end{itemize}

\clearpage
\section*{Summary}
Imputation is often evaluated through pointwise reconstruction error, although scientific inference depends on statistical properties of completed data. We benchmarked seven methods using 116,381 neuropsychological assessment visits across four datasets and 36 missingness settings. ReMasker achieved the lowest mean squared error in 34 settings, whereas a conditional diffusion model achieved the lowest continuous ranked probability score and feature-wise Wasserstein distance in all 36. The methods induced different distortions in diagnostic-group effect sizes and in the proportion of assessment visits with scores below cognitive screening cutoffs. Averaging five diffusion-generated imputations before calculating effect sizes improved pointwise reconstruction but reversed the direction of median effect-size bias relative to averaging effect sizes calculated separately in all 15 diagnostic comparisons at both 50\% and 75\% missingness. Our findings show that the statistical consequences of generative imputation depend on both the evaluation objective and the order of aggregation and analysis. Benchmarks should assess downstream statistical fidelity alongside reconstruction and distributional fidelity.

\textbf{Keywords:} missing data; generative imputation; diffusion models; multiple imputation; distributional fidelity; statistical inference; neuropsychological assessment

\section*{Introduction}

Missing data are pervasive in scientific research, yet what constitutes a good imputation depends on how the completed data will be used. Machine learning benchmarks frequently evaluate imputation through pointwise reconstruction error or downstream predictive performance\cite{jger2021,zhang2025}. Scientific studies, however, often use imputed data to estimate statistical quantities that depend on the underlying data distribution. An imputation method that achieves low pointwise reconstruction error may nevertheless distort the statistical relationships or population-level quantities that researchers seek to estimate. This distinction raises a fundamental question: does the method with the lowest pointwise reconstruction error also best support scientific inference?

This question is particularly relevant to cognitive aging and dementia research, in which neuropsychological test (NPT) scores are frequently incomplete. Neuropsychological test scores may be missing because participants with cognitive impairment have difficulty understanding test instructions or completing assessments, particularly as dementia severity increases\cite{kiselica2021,bellio2020}. The resulting missingness can affect estimates of cognitive impairment and comparisons between diagnostic groups\cite{tan2017}. Recent studies have evaluated imputation for dementia classification\cite{aracri2025} and the harmonization of neuropsychological assessments across cohorts\cite{shishegar2026}. However, low pointwise reconstruction error does not necessarily ensure preservation of the distributional properties required for subsequent statistical analyses.

The distinction between point prediction and distributional prediction is well established in missing-data methodology. Under squared-error loss, the optimal point prediction is the conditional mean of a missing value given the available information. Replacing missing values with conditional means, however, removes conditional variability and can distort the statistical properties of the completed data\cite{little2019,vanbuuren2018}. Previous studies have consequently advocated distributional and inferential criteria for evaluating imputation, including proper imputation scores and measures of multivariate distributional accuracy\cite{nf2023,oberman2024,thurow2024}. In clinical machine learning, previous work has demonstrated that strong classification performance can coexist with poor distributional fidelity of imputed data\cite{shadbahr2023}.

Distributional fidelity encompasses the preservation of individual variable distributions (marginal fidelity) and their joint distributions (multivariate fidelity). However, good distributional fidelity at the overall dataset level does not necessarily ensure preservation of subgroup-specific distributions or downstream statistical estimates. In this study, we use statistical fidelity to refer to the extent to which the imputation and analysis strategy preserves the downstream statistical quantities of interest.

Recent advances in generative modeling provide an opportunity to examine these competing objectives. Unlike methods that produce a single prediction per missing entry, generative imputers can produce multiple plausible values from a learned conditional distribution. Diffusion-based approaches have demonstrated competitive performance on tabular imputation benchmarks\cite{zhang2025}. However, their statistical utility depends not only on the quality of the generated samples but also on how those samples are incorporated into downstream analyses. Averaging generated values provides a point prediction, whereas analyzing each completed dataset separately and pooling the resulting estimates follows the principles of multiple imputation\cite{rubin1987,murray2018}. These strategies need not yield equivalent results for nonlinear statistics.

The consequences of these choices may differ across statistical estimands. A threshold-based estimate depends on the proportion of observations falling below or above a cutoff, whereas a standardized between-group difference depends on both group separation and within-group variability. Although previous work has established the limitations of pointwise evaluation, it remains important to determine how differences in imputation performance translate into distortions of downstream estimates and whether changing the order of aggregation and analysis can produce different statistical estimates from identical generated samples.

Here, we benchmark seven imputation methods using 116,381 neuropsychological assessment visits across four datasets derived from ADNI, NACC, and OASIS-3. We evaluate 36 experimental settings spanning three missingness mechanisms and three missingness rates using metrics of pointwise accuracy, probabilistic prediction, and marginal and multivariate distributional fidelity. We then examine the consequences of imputation for diagnostic-group effect sizes and the proportion of assessment visits with scores below cognitive screening cutoffs. Finally, we compare two orders of aggregation and analysis using the same generated samples---averaging imputed values before calculating effect sizes and averaging effect sizes calculated separately in each completed dataset---to isolate the effect of changing this order.

We show that the preferred imputation method changes with the evaluation objective: ReMasker achieves the lowest mean squared error in 34 of 36 settings, whereas a conditional denoising diffusion probabilistic model (DDPM) achieves the lowest continuous ranked probability score and feature-wise Wasserstein distance in all 36 settings. Moreover, averaging DDPM-generated values before calculating effect sizes improves pointwise reconstruction accuracy but reverses the direction of median effect-size bias relative to averaging separately calculated effect sizes in all 15 diagnostic group comparisons at both 50\% and 75\% missingness. Together, these findings demonstrate that imputation quality cannot be characterized independently of the intended statistical estimand and the subsequent use of imputed values. We argue that imputation benchmarks should evaluate not only the accuracy of reconstructed values but also the extent to which the imputation and analysis strategy preserves quantities of scientific interest.

\section*{Results}

\subsection*{Imputation method rankings depend on the evaluation objective}\label{imputation-method-rankings-depend-on-the-evaluation-objective}

We benchmarked seven imputation methods across four neuropsychological datasets (Table~\ref{tab:cohort}) under three missingness mechanisms (missing completely at random [MCAR], missing at random [MAR], and missing not at random [MNAR]) and three missingness rates (25\%, 50\%, and 75\%), yielding 36 experimental settings (Table~\ref{tab:design}). We evaluated pointwise reconstruction, probabilistic prediction, and marginal and multivariate distributional fidelity, and examined the consequences of imputation for diagnostic-group effect sizes and the proportion of assessment visits with scores below cognitive screening cutoffs. For sampling-based methods (DDPM and multivariate imputation by chained equations, MICE), results were based on five imputations per run unless otherwise specified.

ReMasker achieved the lowest mean squared error (MSE) in 34 of 36 settings and the lowest mean absolute error (MAE) in 32; MissForest ranked first in the remaining settings, all under missing not at random (MNAR; Table~\ref{tab:ranks} and Table S3). In contrast, DDPM achieved the lowest continuous ranked probability score (CRPS) and feature-wise Wasserstein distance in all 36 settings, and ranked first on sliced Wasserstein distance (SWD), correlation preservation error (CPE), and classifier two-sample test (C2ST) accuracy in 27, 23, and 31 settings, respectively. DDPM ranked first on all five probabilistic and distributional metrics in 22 settings. Exploratory crossed-bootstrap intervals for the paired differences between DDPM and the best alternative for each metric excluded zero in all 36 settings for CRPS, feature-wise Wasserstein distance, MSE, and MAE, favoring DDPM on the former two and disfavoring it on the latter two.

Under missing completely at random (MCAR), C2ST accuracy increased with missingness for the single-prediction methods but remained at or below 0.52 for DDPM, despite increases in its SWD and CPE across all datasets. Small differences from chance were nevertheless detectable. At 75\% missingness, participant-level permutation tests rejected exchangeability in 88\%--93\% of DDPM tests across missingness mechanisms in NACC-MoCA, compared with 5\%--11\% in ADNI and 5\%--12\% in OASIS-3. Near-chance accuracy therefore did not establish distributional equivalence (Figure S1).

\subsection*{Averaging conditional draws reduces pointwise reconstruction error}\label{averaging-conditional-draws-reduces-pointwise-reconstruction-error}

\begin{figure}[!ht]\centering
\figplaceholder{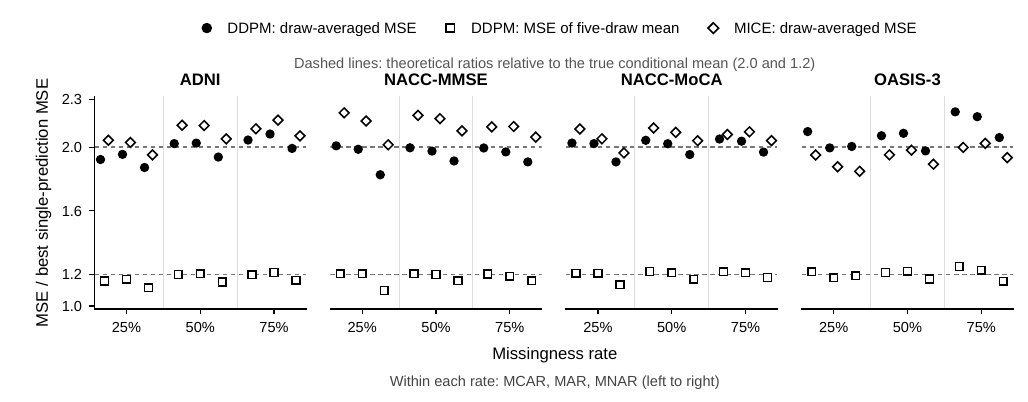}{MSE of sampling-based imputation relative to the best single-prediction method}
\caption[MSE of sampling-based imputation relative to the best single-prediction method]{\textbf{MSE of sampling-based imputation relative to the best single-prediction method.}\newline\textit{Notes.} Each marker corresponds to one experimental setting, summarized across the 30 runs. MSE, mean squared error; DDPM, denoising diffusion probabilistic model; MICE, multivariate imputation by chained equations; MCAR, missing completely at random; MAR, missing at random; MNAR, missing not at random.}
\label{fig:1}
\end{figure}

Across the 36 settings, the draw-averaged MSE of DDPM was 1.83--2.22 times the lowest MSE of a single-prediction method in the corresponding setting; the corresponding range for MICE was 1.85--2.22. Draw-averaged MSE exceeded that of mean imputation in 15 settings for DDPM and 18 for MICE. Averaging the five DDPM draws entry-wise before computing MSE reduced the ratio to 1.10--1.25 (Figure~\ref{fig:1}).

Under exact conditional sampling, the expected MSE of an individual draw is twice that of the true conditional mean, whereas the expected MSE of an average of five independent draws is 1.2 times that of the conditional mean (Methods). The empirical ratios were consistent with this pattern, although the best-performing single-prediction method provides only a practical comparator, not the true conditional mean.

\subsection*{Marginal distributional fidelity does not guarantee subgroup fidelity}\label{marginal-distributional-fidelity-does-not-guarantee-subgroup-fidelity}

\begin{figure}[!ht]\centering
\figplaceholder{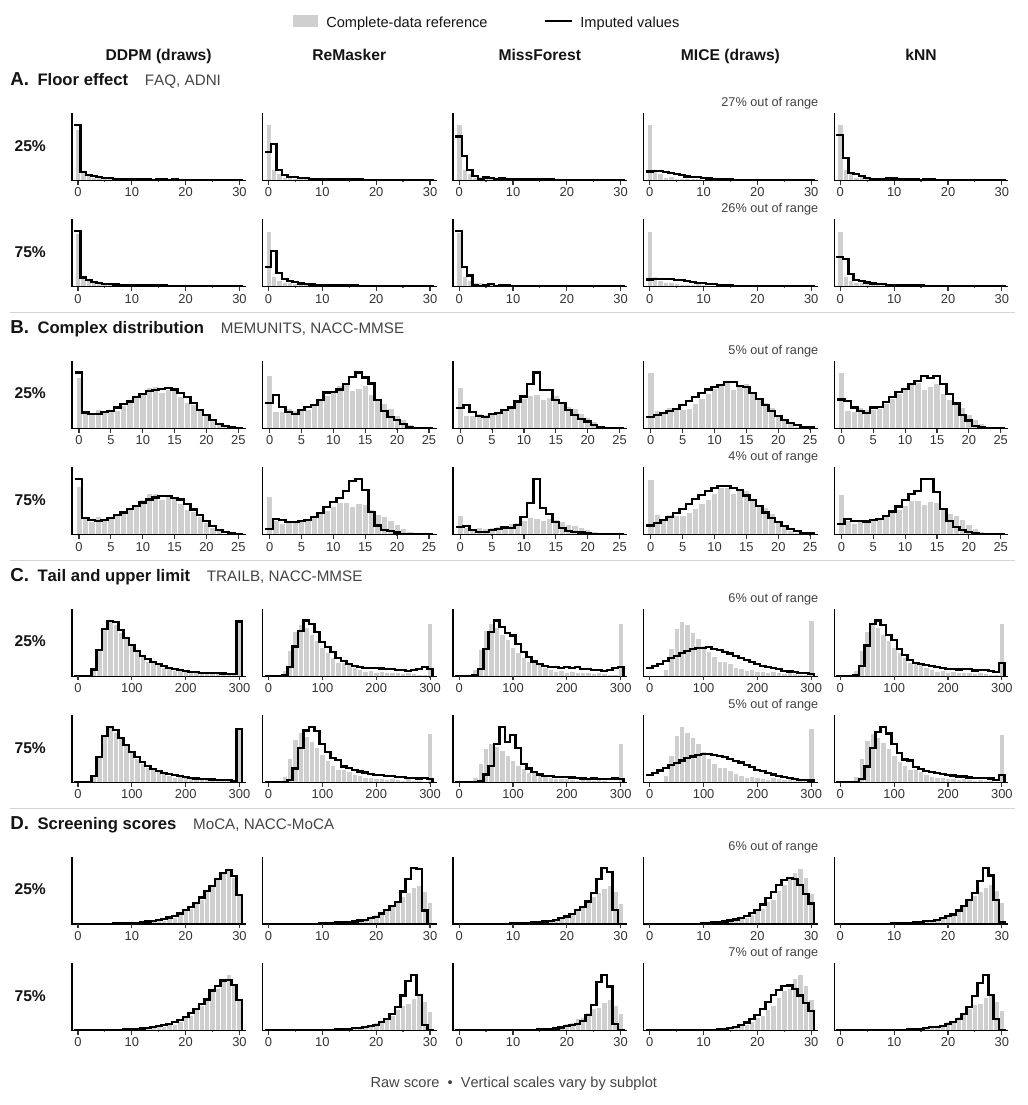}{DDPM better preserves complex features of marginal distributions}
\caption[DDPM better preserves complex features of marginal distributions]{\textbf{DDPM better preserves complex features of marginal distributions.}\newline\textit{Notes.} Gray bars represent the reference values of masked entries, and black step lines represent the imputed values. Histograms show the share of all masked entries by raw score, pooled across 3 seeds \(\times\) 10 masks (30 runs); for DDPM and MICE, all five draws per masked entry were pooled. Annotations indicate the proportion of imputed values outside the valid score range where reported in the source plots. ADNI, Alzheimer's Disease Neuroimaging Initiative; NACC, National Alzheimer's Coordinating Center; DDPM, denoising diffusion probabilistic model; MICE, multivariate imputation by chained equations; kNN, k-nearest neighbors; FAQ, Functional Activities Questionnaire; MMSE, Mini-Mental State Examination; TRAILB, Trail Making Test Part B; MoCA, Montreal Cognitive Assessment.}
\label{fig:2}
\end{figure}

DDPM more closely reproduced several non-Gaussian features of observed score distributions, including the concentration of Functional Activities Questionnaire (FAQ) scores at zero, the floor effect and broader distribution of delayed recall (MEMUNITS), and the accumulation of Trail Making Test Part B scores at the upper time limit (Figure~\ref{fig:2}). ReMasker and kNN tended to concentrate imputations toward the center of the reference distributions. MissForest produced peaks at particular scores, especially at 75\% missingness, whereas MICE generated values outside valid score ranges.

However, preservation of marginal score distributions across all diagnostic groups did not necessarily extend to score distributions within individual diagnostic groups. DDPM increased the within-group standard deviation (SD) of FAQ scores among cognitively normal ADNI visits despite closely reproducing the overall FAQ distribution. Similar increases in variability were observed across datasets, particularly for measures with substantial floor effects, such as the CDR\textsuperscript{\textregistered} Dementia Staging Instrument Sum of Boxes (CDR-SB) and FAQ. MICE showed similar distortions among cognitively normal visits (Figure S2).

\subsection*{Imputation alters effect sizes and proportions below cognitive screening cutoffs}\label{imputation-alters-downstream-effect-sizes-and-screening-estimates}

\begin{figure}[!ht]\centering
\figplaceholder{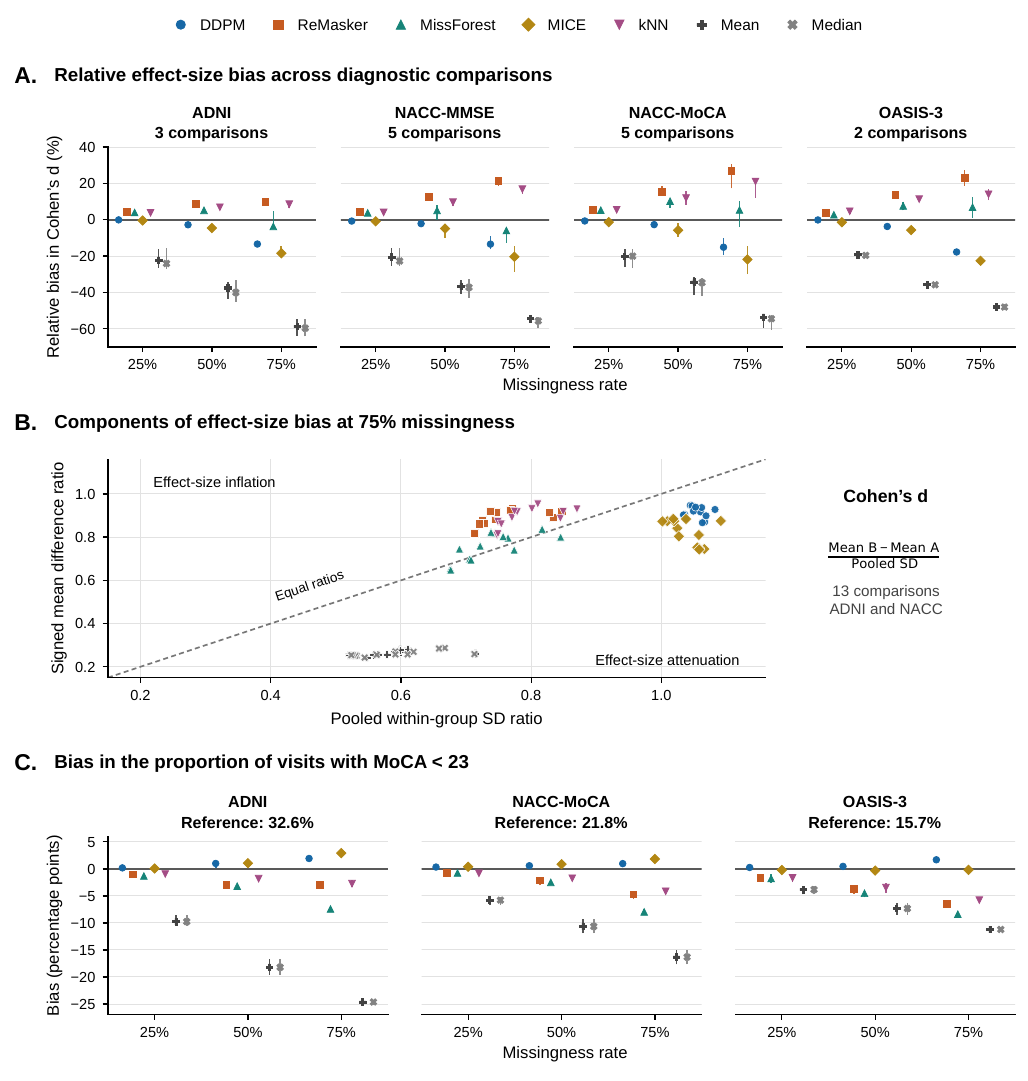}{Imputation bias in effect sizes and cognitive screening estimates}
\caption[Imputation bias in effect sizes and cognitive screening estimates]{\textbf{Imputation bias in effect sizes and cognitive screening estimates.}\newline\textit{Notes.} ADNI, Alzheimer's Disease Neuroimaging Initiative; NACC, National Alzheimer's Coordinating Center; OASIS-3, Open Access Series of Imaging Studies-3; MMSE, Mini-Mental State Examination; MoCA, Montreal Cognitive Assessment; SD, standard deviation; DDPM, denoising diffusion probabilistic model; MICE, multivariate imputation by chained equations; kNN, k-nearest neighbors.}
\label{fig:3}
\end{figure}

Lower pointwise error did not necessarily yield more accurate diagnostic-group effect sizes (Figure~\ref{fig:3}A). At 75\% missingness, median relative bias in Cohen's \(d\) across diagnostic comparisons ranged from +8\% to +31\% for ReMasker and +6.2\% to +21.5\% for kNN. In contrast, DDPM largely preserved effect sizes at 25\% and 50\% missingness but attenuated them by 9\%--20\% at 75\% missingness. MICE showed greater attenuation at high missingness, while mean and median imputation produced the largest reductions across the four datasets (Table S3). Effect-size sign reversals were uncommon (approximately {0.596\%} of estimates) and occurred predominantly with mean and median imputation.

Decomposition of Cohen's \(d\) indicated how distortions in group separation and variability contributed to these differences (Figure~\ref{fig:3}B). At 75\% missingness in ADNI and both NACC datasets, DDPM, ReMasker, and kNN reduced the magnitude of between-group mean differences. ReMasker and kNN also reduced pooled SDs, proportionally more than the mean differences, consistent with inflated effect sizes. In contrast, DDPM slightly increased pooled SDs, consistent with additional attenuation. {OASIS-3 was omitted from Figure~\ref{fig:3}B because of the small number of dementia visits; including OASIS-3 did not change the qualitative conclusion.} For MissForest, reductions in both components partially offset one another in some comparisons (Table S3).

The methods also differed in how well they preserved the proportion of assessment visits with scores below cognitive screening cutoffs (Figure~\ref{fig:3}C). ReMasker, MissForest, and kNN consistently underestimated the proportion of visits with Montreal Cognitive Assessment (MoCA) scores below 23, generally with greater underestimation at higher missingness. Mean and median imputation produced underestimation of up to 25.3 percentage points at 75\% missingness. DDPM estimates remained within 2.2 percentage points of the complete-data reference across datasets with MoCA scores and missingness mechanisms, even at 75\% missingness (Table S3). Similar patterns were observed for Mini-Mental State Examination (MMSE) scores below 24 and alternative cutoffs derived from the training data (Table S4).

\subsection*{Averaging imputed scores before analysis reverses the direction of effect-size bias}\label{averaging-imputed-scores-before-analysis-reverses-the-direction-of-effect-size-bias}

\begin{figure}[!ht]\centering
\figplaceholder{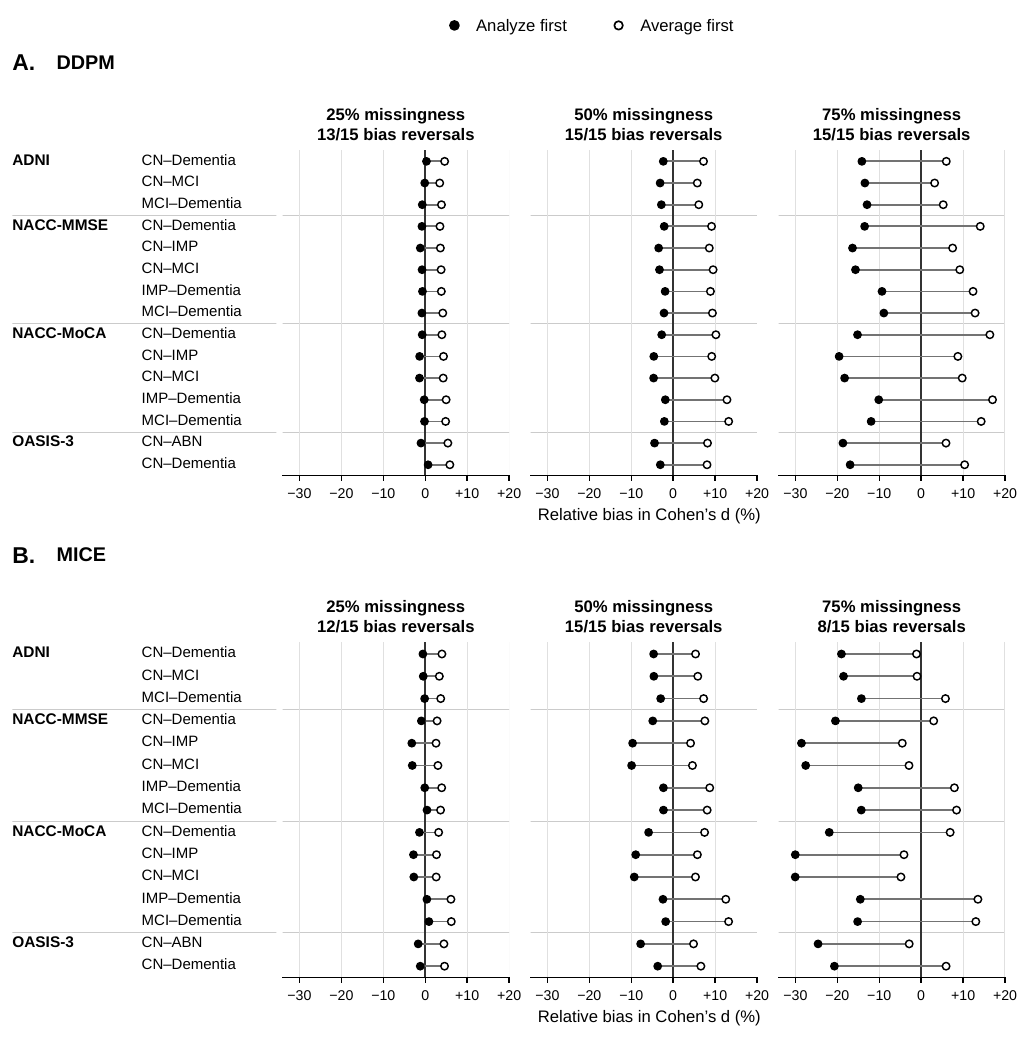}{Averaging scores before analysis can reverse effect-size bias}
\caption[Averaging scores before analysis can reverse effect-size bias]{\textbf{Averaging scores before analysis can reverse effect-size bias.}\newline\textit{Notes.} Connecting segments denote paired estimates, not confidence intervals. CN, cognitively normal; MCI, mild cognitive impairment; IMP, impairment without dementia; ABN, abnormal; DDPM, denoising diffusion probabilistic model; MICE, multivariate imputation by chained equations.}
\label{fig:4}
\end{figure}

We compared two orders of aggregation and analysis using the same five completed datasets: computing Cohen's \(d\) separately in each dataset and averaging the estimates (analyze-first), and averaging imputed scores before computing Cohen's \(d\) (average-first; Figure~\ref{fig:4}).

For DDPM, median relative bias across the 15 diagnostic comparisons ranged from \ensuremath{-}4.7\% to \ensuremath{-}1.9\% at 50\% missingness and from \ensuremath{-}19.5\% to \ensuremath{-}8.9\% at 75\% missingness under analyze-first. Under average-first, the corresponding ranges were +5.8\% to +13.2\% and +3.2\% to +17.0\%. The direction of median relative bias reversed in all 15 comparisons at both missingness rates (Figure~\ref{fig:4}A and Table S3). At 25\% missingness, the direction reversed in 13 of 15 comparisons. MICE exhibited reversals in 12, 15, and 8 of the 15 comparisons at 25\%, 50\%, and 75\% missingness, respectively (Figure~\ref{fig:4}B). Thus, entry-wise averaging, which reduced DDPM's pointwise error (Figure~\ref{fig:1}), changed the direction of downstream effect-size bias without changing the model or its generated samples.

\subsection*{Reference-estimate inclusion declines with increasing missingness}\label{reference-estimate-inclusion-declines-with-increasing-missingness}

We combined effect-size estimates from the five completed datasets using Rubin's rules, which account for both within-imputation and between-imputation variability. Using participant-level bootstrap variance estimates, the proportions of nominal 95\% confidence intervals containing the complete-data effect-size estimate were 96\%, 86\%, and 60\% for DDPM and 94\%, 77\%, and 45\% for MICE at 25\%, 50\%, and 75\% missingness, respectively, averaged across ADNI and the two NACC datasets (Figure S3). Inclusion declined with increasing missingness, particularly in the NACC datasets. These proportions describe inclusion of the complete-data reference estimate, not coverage of a population parameter.

\section*{Discussion}

Imputation performance depended on the evaluation objective. Across four neuropsychological datasets, ReMasker generally achieved the lowest pointwise error, whereas DDPM consistently achieved the lowest marginal Wasserstein distance and CRPS and generally performed best on multivariate distributional and correlation-preservation metrics. Under MCAR, DDPM maintained near-chance C2ST accuracy even as SWD and CPE increased with missingness, illustrating that classifier-based distinguishability, distributional distances, and correlation preservation capture complementary aspects of distributional fidelity. The completed datasets also differed in diagnostic-group effect sizes and in the proportion of assessment visits with scores below cognitive screening cutoffs. Crucially, using the same generated samples, changing only the order of averaging imputed values and calculating effect sizes reversed the direction of median effect-size bias for DDPM in all 15 diagnostic comparisons at both 50\% and 75\% missingness. These findings highlight two distinct decisions in generative imputation: which distribution or point prediction to estimate, and how to use the resulting values in downstream analysis.

The distinction between reconstructing individual missing entries and preserving statistical properties is well established in multiple-imputation research\cite{rubin1987,sterne2009,murray2018}. Prior work has also developed distribution-oriented imputation scores and advocated distributional and inferential criteria in method evaluation\cite{nf2023,oberman2024,thurow2024}. Nevertheless, reconstruction metrics remain prominent in machine-learning benchmarks, including comparisons of recent diffusion-based methods\cite{jger2021,zhang2025}. A recent large-scale benchmarking preprint further emphasizes distributional prediction\cite{grzesiak2025}. Our findings demonstrate how differences in imputation performance translate into systematic biases in downstream statistical estimates and how the order of aggregation and analysis can reverse the direction of effect-size bias. Under squared-error loss, the optimal point predictor is the conditional mean, whereas an independent draw from the correct conditional distribution incurs additional sampling variance. Under the assumptions in Methods, drawing one sample doubles expected MSE relative to the true conditional mean; averaging five reduces the ratio to 1.2. The empirical results for DDPM and MICE were consistent with the single-draw prediction of this analysis, and averaging DDPM draws reduced MSE as expected. Thus, high draw-averaged MSE need not indicate poor conditional-mean estimation, consistent with the distinction emphasized by Näf et al.\cite{nf2023}. Although the true conditional mean is unknown, the observed MSE ratios are consistent with the expected contribution of sampling variability to reconstruction error.

The downstream consequences of imputation depend on the estimand. DDPM reproduced several non-Gaussian characteristics of individual score distributions and more closely preserved the proportion of visits below the evaluated cognitive screening cutoffs. However, preserving marginal score distributions across all diagnostic groups did not guarantee preservation of score distributions within individual diagnostic groups. DDPM and MICE increased within-group variability for some measures, particularly those with floor effects among cognitively normal visits. Decomposing Cohen's \(d\) helped explain why some methods inflated effect sizes while others attenuated them. ReMasker and kNN reduced both between-group mean differences and within-group variability, with proportionally greater reductions in the latter. DDPM instead combined smaller group differences with somewhat greater pooled variability. An apparently accurate aggregate effect size can therefore result from compensating errors in its components. These results motivate evaluating the statistical features relevant to an intended estimand, rather than treating marginal distributional fidelity as a guarantee of downstream statistical fidelity.

The effects of aggregation provide a particularly direct illustration of this distinction. Averaging imputed entries suppresses variation across conditional draws and improves squared-error reconstruction, but computing a nonlinear statistic from the resulting completed table is not equivalent to pooling statistics from separately completed tables. In our benchmark, this choice reversed the direction of median effect-size bias for DDPM at moderate and high missingness, and for MICE under many conditions. As the generated samples were identical in the two strategies, these differences reflect the aggregation procedure rather than a difference in learned models. This extends established multiple-imputation principles\cite{rubin1987,murray2018} to modern generative imputation: the evaluation and analysis protocol must specify whether generated samples are intended as an ensemble for point prediction or as multiple completed datasets for statistical estimation.

Such distortions can have practical consequences. For example, under an approximate fixed-design power calculation in which the required sample size scales inversely with the squared standardized effect size\cite{cohen1988}, a 20\% inflation in effect-size magnitude would produce a planned sample size approximately 31\% smaller than that obtained using the reference effect size. Conversely, attenuation could lead to larger sample-size requirements. Threshold-based statistics are sensitive to a different feature of the distribution: the mass below the cutoff. DDPM preserved the MoCA screening proportion closely in this benchmark, despite attenuating group effect sizes at high missingness. This contrast illustrates why an imputation method suitable for one analysis may be unsuitable for another. These are visit-level screening proportions, not estimates of population disease prevalence or diagnostic accuracy.

Accounting for imputation uncertainty is an important component of statistical inference. Using Rubin's rules with participant-level bootstrap variance estimates, we found that inclusion of complete-data reference effect sizes declined as missingness increased. This analysis quantifies how consistently uncertainty intervals contain the effect sizes obtained before artificial masking, rather than estimating coverage of unknown population parameters. Because the five imputations within each run were generated from the same fitted model, they capture variability across imputation draws but do not fully account for model-fitting uncertainty. These findings highlight the importance of evaluating uncertainty alongside pointwise reconstruction and statistical fidelity.

Our benchmark used simulated missingness mechanisms, including MNAR, to enable controlled comparisons against known reference values. Real clinical missingness may also involve self-masking and protocol-dependent assessment availability, and restricting the benchmark to initially complete visits may favor participants able to complete the assessment battery. Diagnosis was deliberately excluded from the imputation models to enable label-independent imputation and avoid reliance on diagnostic information that may be unavailable in downstream prediction tasks or introduce target leakage when diagnosis itself is the prediction target. This design also allowed us to examine whether diagnostic-group differences were preserved without explicitly conditioning on group membership. When diagnostic labels are available and group-level inference is the primary objective, incorporating diagnosis may further improve alignment between the imputation and analysis models\cite{meng1994,sterne2009}. ReMasker used validation MSE for checkpoint selection, whereas the other methods followed their respective training protocols. Differences in model selection criteria may have influenced the relative pointwise performance. Some estimates, particularly the OASIS-3 dementia comparison with only 12 dementia visits, are imprecise. Analyses were visit-weighted rather than participant-weighted, and the benchmark did not assess longitudinal trajectory estimation.

Our findings support evaluation of imputation at three levels: individual prediction, distributional fidelity (marginal, multivariate, and subgroup-specific), and statistical fidelity (accuracy of downstream estimates). For generative methods, the aggregation procedure is part of the statistical method and should be reported and evaluated explicitly. Rather than seeking a universally optimal imputer, benchmarks should assess whether the imputation and analysis strategy jointly supports the intended scientific use.

\section*{Experimental procedures}

\subsection*{Resource availability}\label{resource-availability}

\textbf{Lead contact.} Requests for further information should be directed to the lead contact, Eun-Sol Kim (eunsolkim@hanyang.ac.kr).

\textbf{Materials availability.} This study did not generate new materials.

\textbf{Data and code availability.} ADNI (\url{https://adni.loni.usc.edu/}), NACC (\url{https://naccdata.org/}), and OASIS-3 (\url{https://sites.wustl.edu/oasisbrains/}) data are available to qualified researchers through their respective data access procedures and agreements. Participant-level data cannot be redistributed under these agreements. We will release the cohort-construction scripts, feature lists, deterministic partition regeneration code, and source-release identifiers, together with mask generation, imputation, evaluation, and figure- and table-generation scripts in a public code repository upon publication. Trained model weights will not be publicly distributed to minimize potential disclosure risks associated with models trained on sensitive human participant data. Researchers with approved access to the original datasets can retrain the models using the released code and documented training configurations.

{Experiments were conducted using Python 3.12.13, PyTorch 2.5.1+cu121 (CUDA 12.1, cuDNN 9.1), NVIDIA driver 560.35.03, NumPy 2.5.4, pandas 3.0.6, SciPy 1.17.1, and scikit-learn 1.8.0, on an NVIDIA RTX A6000 GPU and an AMD Ryzen Threadripper PRO 7965WX CPU with 251 GB RAM.}
% Pending: archive DOI.

\textbf{AI-assisted research workflow.} ChatGPT (OpenAI), Claude (Anthropic), and Gemini (Google) were used as research assistants during experimental planning, code development and debugging, analysis, interpretation, and visualization. The quantitative evaluations and figures were produced using the computational and statistical procedures described in this manuscript; AI assistance did not constitute a separate imputation method or statistical estimator. The authors are responsible for reviewing and verifying the resulting code, analyses, and scientific interpretations.

\subsection*{Data sources and cohort construction}\label{data-sources-and-cohort-construction}

We used neuropsychological test (NPT) scores from four datasets derived from three cohorts: the Alzheimer's Disease Neuroimaging Initiative (ADNI-GO, ADNI-2, ADNI-3 and ADNI-4)\cite{weiner2025}, National Alzheimer's Coordinating Center Uniform Data Set (NACC-MMSE, UDS versions 1--3; NACC-MoCA, UDS versions 3--4)\cite{beekly2007}, and the Open Access Series of Imaging Studies (OASIS-3)\cite{lamontagne2019}. Established in 2003 as a public-private partnership under the leadership of Michael W. Weiner, ADNI was initially designed to investigate whether multimodal imaging, biological markers, and cognitive assessments could jointly track disease progression in MCI and early Alzheimer's disease. Its current objectives include biomarker validation for clinical trials, enhanced cohort diversity and generalizability, and broad scientific access to data on Alzheimer's disease diagnosis and progression. For further information, see \url{https://adni.loni.usc.edu/}. ADNI-1 was excluded because the Montreal Cognitive Assessment (MoCA) was unavailable. NACC-MMSE included 110 visits from UDS version 3 for which MMSE was reported using Form C1. {The data snapshots were obtained on April 18, 2026 (ADNI), May 14, 2026 (NACC, Freeze 73), and May 19, 2026 (OASIS-3, Release 2.0).}
{NACC-MMSE included visits from June 2005 to October 2017 (UDS v1: 12,463; v2: 42,305; v3: 110), and NACC-MoCA included visits from March 2015 to February 2026 (UDS v3: 52,355; v4: 2,526). Each dataset included 38 ADRCs, with 46 unique ADRCs across both datasets.}

The unit of analysis was a visit. {The ADNI test set included 162 participants and 522 visits; all 522 visits were used for effect-size analyses.}
All eligible visits were retained for each participant. To establish reference values for artificial masking, we included only visits with complete values for all selected features. The resulting datasets comprised 5,225 visits and 16 features (ADNI), 54,878 visits and 15 features (NACC-MMSE), 54,881 visits and 17 features (NACC-MoCA), and 1,397 visits and 22 features (OASIS-3). The NACC datasets shared 5,482 participants but no visits. Feature definitions are provided in Table S1. In ADNI, the two items that distinguish ADAS-Cog-13 from ADAS-Cog-11 (item 4, delayed word recall; item 13, number cancellation) were included as separate features.

Datasets were partitioned into training, validation, and test sets (8:1:1) by participant using diagnosis-stratified grouped ten-fold splitting (StratifiedGroupKFold), with one fold each for validation and testing. Among 100 random seeds and all validation/test-fold combinations, the split with partition sizes and diagnosis proportions closest to the targets was selected without using model performance. All visits of each participant remained in the same partition within a dataset.

All features were standardized using training-set means and SDs. Imputation evaluation metrics were computed on this scale, and clinical screening thresholds were applied on the original score scale. Diagnosis was excluded from the imputation inputs and retained for downstream comparisons.

This secondary analysis used de-identified data from ADNI, NACC, and OASIS-3; informed consent was obtained in the original studies. The Hanyang University Institutional Review Board confirmed that the analysis was exempt from review (No.~HYUIRB-202612-013).

\subsection*{Missingness simulation}\label{missingness-simulation}

We simulated missing completely at random (MCAR), missing at random (MAR), and missing not at random (MNAR)\cite{rubin1976,sterne2009} at nominal missingness rates of 25\%, 50\%, and 75\%, yielding nine settings per dataset. Ten independently generated test masks per setting were shared by all methods and seeds.

Under MCAR, entries were initially masked independently of their values. Under MAR, \(d_c\) conditioning features were selected randomly and remained fully observed, where \(d_c=\lfloor0.3d\rfloor\) at 25\% and 50\% missingness and \(\max(\lfloor0.1d\rfloor,1)\) at 75\% missingness, where d is the number of features. Non-conditioning features were masked according to logistic models of the unstandardized conditioning features. Weights were sampled from \(\mathcal{N}(0,1)\) and normalized so the linear predictors had unit variance. Intercepts were calibrated separately within each split by bisection to produce an expected non-conditioning-feature missingness rate of \(p/(1-d_c/d)\), and thus an expected overall rate p before row-level adjustment.

For MNAR, following the masking procedure of Zhang et al.\cite{zhang2025}, non-conditioning features were masked using the same logistic models with intercepts calibrated to p.~Conditioning features were subsequently masked independently with probability p, allowing missingness to depend on values that were themselves unobserved. This procedure did not include self-masking MNAR.

After mask generation, every row was required to contain at least one observed and one masked entry. Under MAR, any additional masked entry was drawn from non-conditioning features. Across the ten test masks, mean realized missingness rates deviated by no more than 0.005 from nominal rates in each setting (individual OASIS-3 masks ranged from 0.232 to 0.273 at 25\% missingness). See Table S3.

\subsection*{Imputation methods}\label{imputation-methods}

We compared seven methods: a conditional denoising diffusion probabilistic model (DDPM)\cite{ho2020}, ReMasker\cite{du2024}, a predictive-sampling implementation of multivariate imputation by chained equations (MICE)\cite{vanbuuren2011}, a train-fitted MissForest implementation\cite{stekhoven2012}, k-nearest neighbors imputation (kNN)\cite{troyanskaya2001}, and mean and median imputation. DDPM and MICE generated five imputations for each missingness mask; all other methods generated one. Models and preprocessing statistics were fitted on training data only, with validation used for ReMasker checkpoint selection.

\textbf{Conditional DDPM. }The denoiser was a Transformer encoder--decoder processing all feature tokens. At each reverse step, its input was \(m\odot x_t+(1-m)\odot x_{\mathrm{obs}}\), where m = 1 denotes a missing entry, \(x_t\) is the current noisy state, and \(x_{\mathrm{obs}}\) denotes observed standardized values. Feature values, feature-identity, masks, and diffusion timesteps were represented by embeddings. A separate model was trained for each dataset, missingness mechanism, and rate, with three seeds (42, 43, 44; 108 models overall). Training masks were regenerated each epoch according to the target setting, and the added noise was predicted by minimizing MSE at masked positions.

We used a cosine noise schedule (s = 0.008 with T = 1,000)\cite{nichol2021} and 100 deterministic DDIM sampling steps (\(\eta=0\))\cite{song2021}. Independent Gaussian initializations yielded five imputations; predicted clean values were clipped at each sampling step to the training feature ranges expanded by 10\% on each side. Observed entries remained fixed.

The architecture and training hyperparameters varied by dataset as shown in Table S2. All feed-forward dimensions were four times embedding widths. AdamW used \(\beta_1=0.9,\ \beta_2=0.95\), with a linear warm-up over 5\% of epochs followed by half-cycle cosine decay to 1\% of the peak learning rate. The final-epoch exponential moving average (EMA) weights were used without validation-based selection or early stopping.

\textbf{ReMasker. }ReMasker was trained with an embedding width of 32, four encoder and four decoder Transformer layers with four attention heads and an MLP ratio of 4. As with DDPM, models were trained separately for each target missingness setting and seed (42, 43, 44). Training used 600 epochs, batch size 64, base learning rate \(10^{-3}\) (scaled by batch size/64), 40 warm-up epochs, and minimum learning rate \(10^{-5}\). The checkpoint with the lowest validation MSE was selected.

\textbf{MICE.} A Bayesian ridge regression (scikit-learn BayesianRidge, default hyperparameters) was fitted for each feature using all other features in the complete standardized training set. Coefficients were fitted once; masked test entries were initialized with training means and updated over ten rounds in order of increasing missingness. Each update sampled the regression's posterior predictive distribution, following scikit-learn's IterativeImputer with sample\_posterior = True. Five independent chains generated five imputations per mask.

\textbf{MissForest.} RandomForestRegressor models (100 trees, unrestricted depth, minimum leaf size 1) were fitted per feature on unstandardized complete training data, with random states determined by seed and feature index. Masked test entries were initialized with training medians and iteratively updated for at most ten rounds, stopping when the relative change was below \(10^{-4}\). Test data were not used for model fitting.

\textbf{kNN. }For each test row, the five nearest training rows (including ties at the fifth distance) were identified using root-mean-square Euclidean distance over observed standardized features. Missing values were replaced with the unweighted mean of the corresponding neighbor values.

\textbf{Mean and median. }Masked entries were replaced with their training-set feature means or medians.

\subsection*{Evaluation metrics and statistical comparisons}\label{evaluation-metrics-and-statistical-comparisons}

Seven metrics addressed three evaluation objectives: pointwise accuracy (MSE, MAE), probabilistic prediction (CRPS), and distributional fidelity (marginal: feature-wise first-order Wasserstein distance \(W_1\); multivariate: SWD and C2ST accuracy; correlation structure: CPE). MSE, MAE, CRPS, and feature-wise \(W_1\) were computed at artificially masked entries; SWD, CPE, and C2ST compared the completed and complete reference tables (including unmasked entries).

\textbf{Pointwise accuracy and probabilistic prediction.} For sampling-based methods, MSE and MAE were calculated on each completed dataset and averaged across the five draws (draw-averaged errors). This estimates the expected error of an individual generated draw rather than the error of the mean prediction. For comparison, we also computed metrics after entry-wise averaging the five draws (score mean).

For reference value y and S imputed values \(x_1,\ldots,x_S\), the CRPS of the empirical predictive distribution was\cite{gneiting2007}

\[\operatorname{CRPS}=\frac{1}{S}\sum_{s=1}^S|x_s-y|-\frac{1}{2S^2}\sum_{s=1}^S\sum_{r=1}^S|x_s-x_r|.\]

The score was computed per masked entry using all five samples for DDPM and MICE and then averaged. For single-prediction methods (S = 1), it reduces to absolute error and therefore averages to MAE. This is the CRPS of each finite predictive ensemble, without a correction for ensemble size\cite{ferro2014}.

\textbf{Marginal and multivariate distributional fidelity.} To assess marginal distributional fidelity, feature-wise \(W_1\) was calculated between the imputed and reference values at masked entries for each feature, then averaged across features\cite{villani2009}. To assess multivariate distributional fidelity, SWD was the first-order Wasserstein distance averaged across 128 unit-sphere projection directions\cite{kolouri2019}, sampled as normalized standard Gaussian vectors and fixed within each dataset. To assess correlation structure preservation, CPE was defined as the normalized Frobenius norm of the difference between Pearson correlation matrices:

\[\operatorname{CPE}=\frac{\|R_{\mathrm{imp}}-R_{\mathrm{ref}}\|_F}{\|R_{\mathrm{ref}}\|_F}.\]

where \(R_{\mathrm{imp}}\) and \(R_{\mathrm{ref}}\) are the completed- and reference-table correlation matrices. \(W_1\), SWD, and CPE were computed separately for each completed table and averaged over the five imputations where applicable.

\textbf{Classifier two-sample evaluation of multivariate distributional fidelity.} Following Lopez-Paz and Oquab\cite{lopezpaz2017}, reference and paired completed test rows were labeled 0 and 1, respectively. {For ADNI, the two classes comprised 522 rows each (1,044 rows in total), corresponding to the same 522 test visits.} A multilayer perceptron (one hidden layer, 20 ReLU units) was trained on standardized inputs with binary cross-entropy, Adam (learning rate \(10^{-3}\), batch size 128, no weight decay), and 100 epochs without early stopping. Five-fold participant-grouped, label-stratified cross-validation kept all visits from each participant, including both row versions, in a single fold. Folds were shared across methods for each dataset, setting, and mask. Held-out predictions were pooled to compute accuracy (chance = 0.5); AUC and 2(AUC \ensuremath{-} 0.5) were also recorded.

To assess evidence against participant-level paired exchangeability, we used 199 permutations. In each permutation, reference and completed labels were swapped jointly for all visits of each participant with probability 0.5, and classifiers were retrained on the same five folds. The one-sided permutation p-value was (1 + k)/(199 + 1), where k was the number of permuted accuracies at least as large as the observed accuracy. We recorded the proportion of individual tests with \(p\leq0.05\). For DDPM and MICE, each completed table was tested separately; accuracies were averaged across imputations. These tests are exploratory and do not establish equivalence of distributions when the null is not rejected.

\textbf{Statistical comparisons.} Each setting comprised 30 runs (3 seeds \ensuremath{\times} 10 test masks). Seed changes affected DDPM and ReMasker training, MissForest forests, and MICE draws; kNN, mean, and median produced identical outputs across seeds for a given mask. Except for CRPS and explicit score-mean or Rubin's-rule analyses, metrics and estimates were calculated per completed dataset, averaged over imputations within each run, and then summarized over runs. Metrics are reported as the mean and SD across runs. Variability was also decomposed into seed and mask components.

Within settings, methods were ranked on mean metric values, assigning equal ranks to ties. Pairwise ranking consistency was assessed by counting paired runs in which one method outperformed another (at least 26/30 defined a clear ranking). For the first- versus second-ranked methods and DDPM versus the best alternative for each metric, 95\% intervals for mean paired metric differences were estimated from 4,000 crossed bootstrap resamples, independently resampling seeds and masks with replacement. These intervals describe exploratory variability across seeds and masks conditional on the datasets and partitions; they do not provide multiplicity- or method-selection-adjusted inference across populations.

\subsection*{Sampling and pointwise error}\label{sampling-and-pointwise-error}

For sampling-based methods we additionally evaluated the MSE of the entry-wise mean of S = 5 draws. Let Y denote the missing value and \(X_1,\ldots,X_S\) independent imputed draws from the same true conditional distribution given the observed information and missingness pattern, with conditional mean \(\mu\) and variance \(\sigma^2\). If Y and the draws are conditionally independent, then

\[\mathbb{E}[(Y-\mu)^2]=\sigma^2,\]

\[\mathbb{E}[(Y-X_1)^2]=2\sigma^2,\]

\[\mathbb{E}[(Y-\bar X_S)^2]=\sigma^2(1+1/S).\]

The expectations are conditional on the observed information and missingness pattern. Relative to the MSE of the true conditional mean, the expected MSE ratios are therefore 2.0 for one draw and 1.2 for five averaged draws. Empirically, we normalized MSE by the lowest MSE among the single-prediction methods in each setting, a practical comparator rather than a known theoretical minimum.

\subsection*{Marginal and diagnostic-subgroup distributions}\label{marginal-and-diagnostic-subgroup-distributions}

\textbf{Empirical distributions.} Histograms compared reference and imputed values at masked entries under MCAR at 25\% and 75\% missingness. Entries were pooled over all 30 runs and all five imputations for sampling-based methods. Bin widths were derived from valid score ranges (1 for ranges \(\leq 35\); 2 for \(\leq 100\); 5 for \(\leq 150\); 10 for wider ranges; 0.5 for CDR-SB), with bins centered on score values. Imputations were unrounded. Out-of-range values contributed to the denominator, and their proportion was annotated when it exceeded 0.5\%. Four illustrative scores were selected for Figure~\ref{fig:2}: ADNI FAQ, NACC-MMSE MEMUNITS and TRAILB, and NACC-MoCA MoCA.

\textbf{Diagnostic groups.} Visit-level labels defined groups. In ADNI (DX), the groups were cognitively normal (CN), mild cognitive impairment (MCI), and dementia. In NACC (NACCUDSD), CN corresponded to code 1, MCI to code 3, dementia to code 4, and impairment without dementia (IMP) to codes 2 and 3. IMP therefore overlapped with MCI. In OASIS-3 (DX1), CN comprised cognitively normal visits; dementia included labels of any etiology excluding uncertain dementia; abnormal (ABN) comprised all labelled non-CN visits, including dementia, uncertain dementia, and ``0.5 in memory only.'' ABN therefore included the dementia group.

Diagnostic-group counts are provided in Table~\ref{tab:cohort}.

\textbf{Within-group variability.} The SD of each feature was computed in each diagnostic group using all visits in the completed and reference test tables. The ratio \(\mathrm{SD}_{\mathrm{imp}}/\mathrm{SD}_{\mathrm{ref}}\) was calculated separately for each imputation, averaged over imputations within each run, then averaged over 30 runs. No reference SD was zero; no adjustment was applied to small nonzero SDs. {In Figure S2, points are means across the three missingness mechanisms; error bars represent the root mean square of the mechanism-specific SDs across 30 runs (3 seeds $\times$ 10 masks), not standard errors or confidence intervals.}

\subsection*{Downstream statistical estimates}\label{downstream-statistical-estimates}

\textbf{Between-group effect sizes.} We computed Cohen's \(d\)\cite{cohen1988} for each feature and diagnostic comparison in the reference and completed test tables, using all visits in each group. Comparisons included CN--MCI, MCI--dementia, and CN--dementia in ADNI and both NACC datasets; CN--IMP and IMP--dementia additionally in each NACC dataset; and CN--dementia and CN--ABN in OASIS-3 (15 comparisons overall). The comparisons were not independent because some groups overlapped.

For less impaired group A and more impaired group B,

\[d=\frac{\bar x_B-\bar x_A}{s_p},\]

\[s_p=\sqrt{\frac{(n_A-1)s_A^2+(n_B-1)s_B^2}{n_A+n_B-2}},\]

where n and s denote the number of visits and sample SD. Signed bias was \(d_{\mathrm{imp}}-d_{\mathrm{ref}}\) and relative bias was \(100(d_{\mathrm{imp}}/d_{\mathrm{ref}}-1)\). When effect sizes had the same sign, positive and negative relative biases indicated inflation and attenuation, respectively. The smallest absolute reference d was 0.23; all estimates, including sign reversals, were retained.

To examine the components of effect-size distortion, we calculated the ratio of signed between-group mean differences (\(\Delta_{\mathrm{imp}}/\Delta_{\mathrm{ref}}\)) and of pooled SDs (\(s_{p,\mathrm{imp}}/s_{p,\mathrm{ref}}\)) for each feature and comparison. For each individual estimate, \(d_{\mathrm{imp}}/d_{\mathrm{ref}}\) equals the ratio of these two component ratios. Ratios and effect-size estimates were averaged across imputations within each run and across the 30 runs, and median summaries were calculated across feature--missingness mechanism combinations within each diagnostic comparison and missingness rate. Since component ratios were summarized separately, ratios of their medians need not equal the median effect-size ratio. In Figure~\ref{fig:3}A, markers show the median of diagnostic-comparison summaries, and whiskers span their minimum and maximum.

\textbf{Cognitive screening estimates.} We computed the proportion of visits with MMSE below 24 (ADNI, NACC-MMSE, OASIS-3) or MoCA below 23 (ADNI, NACC-MoCA, OASIS-3). We used these as illustrative screening thresholds rather than diagnostic criteria; MMSE thresholds of 23--24 have been commonly used in dementia screening studies\cite{tsoi2015}, while a subsequent meta-analysis identified a MoCA cutoff of 23 as an alternative to the originally proposed cutoff of 26\cite{nasreddine2005,carson2018}. Imputed scores were rounded to the nearest integer before applying thresholds; observed scores were unchanged. Bias was expressed in percentage points relative to the complete-data proportion. Estimates were averaged over imputations within each run and across the 30 runs. In Figure~\ref{fig:3}C, markers and whiskers show the mean and range across missingness mechanisms, respectively.

\subsection*{Aggregation of multiple imputations}\label{aggregation-of-multiple-imputations}

For DDPM and MICE, we compared two strategies using identical generated samples. Analyze-first (draw average) computed Cohen's \(d\) separately in each of the five completed datasets and averaged the estimates, corresponding to the multiple-imputation point estimate\cite{rubin1987}. Average-first (score mean) averaged the five imputed values entry-wise, generated one completed dataset, and computed Cohen's \(d\) once. This paired comparison isolated the consequences of sample aggregation from differences in generated samples.

\subsection*{Uncertainty estimation and reference-estimate inclusion}\label{uncertainty-estimation-and-reference-estimate-inclusion}

For S = 5 imputations, we pooled effect-size estimates using Rubin's rules\cite{rubin1987}:

\[\bar d=\frac1S\sum_{s=1}^S d_s,\]

\[\bar U=\frac1S\sum_{s=1}^S U_s,\]

\[B=\frac1{S-1}\sum_{s=1}^S(d_s-\bar d)^2,\]

\[T=\bar U+(1+1/S)B,\]

where \(U_s\) is the within-imputation variance of \(d_s\) and B is the between-imputation variance. We estimated \(U_s\) using 1,000 participant-level bootstrap resamples, retaining all visits of each sampled participant together. {For ADNI, the bootstrap sampling units were the 162 test participants.} Nominal 95\% intervals were \(\bar d\pm t_{0.975,\nu}\sqrt{T}\), with \(\nu=(S-1)(1+1/r)^2\) and \(r=(1+1/S)B/\bar U\). For single-prediction methods and average-first, intervals treated imputed values as observed and used \(d\pm1.96\sqrt U\), with U estimated by the same bootstrap procedure.

We measured the proportion of nominal 95\% intervals containing the complete-data effect-size estimate (\(d_{\mathrm{ref}}\)), across features, diagnostic comparisons, missingness mechanisms, and runs for each dataset and missingness rate. Dataset-level proportions were averaged with equal weight across ADNI and both NACC datasets; OASIS-3 was reported separately. This evaluates reference-estimate inclusion, not frequentist coverage of an unknown population parameter.

\subsection*{Sensitivity analyses}\label{sensitivity-analyses}

Primary reconstruction and effect-size analyses used unrounded values. Sensitivity analyses repeated them after clipping imputed values to valid score ranges and rounding to valid score units (integers, 0.5 for CDR-SB, 1/3 for ADAS-Cog totals, 1/6 for the Simon task, and allowed digit-span lengths; TRABSCOR capped at 300 s). Each draw was rounded before analyze-first; the averaged value was rounded before average-first. Apart from clipping predicted clean DDPM values to expanded training ranges during sampling, primary imputations were not clipped.

We repeated effect-size analyses using only visits masked for the feature being analyzed. In the NACC datasets, we also repeated analyses involving IMP using MCI alone (code 3). Screening analyses additionally examined unrounded imputed scores, masked visits only, MoCA cutoffs from 23 to 26, and dataset-specific cutoffs selected on training data to maximize Youden's J (sensitivity + specificity \ensuremath{-} 1)\cite{youden1950} for CN versus dementia. The data-derived thresholds were MMSE below 27 (ADNI) or 28 (NACC-MMSE, OASIS-3), and MoCA below 23 (ADNI, OASIS-3) or 24 (NACC-MoCA). {The clipping-and-rounding effect-size summary in Table S4 refers to analyze-first.}

\section*{Acknowledgments}
Data collection and sharing for the Alzheimer's Disease Neuroimaging Initiative (ADNI) is funded by the National Institute on Aging (National Institutes of Health Grant U19AG024904). The grantee organization is the Northern California Institute for Research and Education. In the past, ADNI has also received funding from the National Institute of Biomedical Imaging and Bioengineering, the Canadian Institutes of Health Research, and private sector contributions through the Foundation for the National Institutes of Health (FNIH) including generous contributions from the following: AbbVie; Alzheimer's Association; Alzheimer's Drug Discovery Foundation; Araclon Biotech; BioClinica, Inc.; Biogen; Bristol-Myers Squibb Company; CereSpir, Inc.; Cogstate; Eisai Inc.; Elan Pharmaceuticals, Inc.; Eli Lilly and Company; EuroImmun; F. Hoffmann-La Roche Ltd and its affiliated company Genentech, Inc.; Fujirebio; GE Healthcare; IXICO Ltd.; Janssen Alzheimer Immunotherapy Research \& Development, LLC.; Johnson \& Johnson Pharmaceutical Research \& Development LLC.; Lumosity; Lundbeck; Merck \& Co., Inc.; Meso Scale Diagnostics, LLC.; NeuroRx Research; Neurotrack Technologies; Novartis Pharmaceuticals Corporation; Pfizer Inc.; Piramal Imaging; Servier; Takeda Pharmaceutical Company; and Transition Therapeutics.

The NACC database is funded by NIA/NIH Grant U24 AG072122. NACC data are contributed by the NIA-funded ADRCs: P30 AG062429 (PI James Brewer, MD, PhD), P30 AG066468 (PI Oscar Lopez, MD), P30 AG062421 (PI Teresa Gomez-Isla, MD), P30 AG066509 (PI Thomas Grabowski, MD), P30 AG066514 (PI Mary Sano, PhD), P30 AG066530 (PI Helena Chui, MD, Arthur Toga, PhD), P30 AG066507 (PI Marilyn Albert, PhD), P30 AG066444 (PI David Holtzman, MD), P30 AG066518 (PIs Lisa Silbert, MD, Kevin Duff, PhD), P30 AG066512 (PI Thomas Wisniewski, MD), P30 AG066462 (PI Scott Small, MD), P30 AG072979 (PI David Wolk, MD), P30 AG072972 (PIs Charles DeCarli, MD, Rachel Whitmer, PhD), P30 AG072976 (PI Andrew Saykin, PsyD), P30 AG072975 (PI Julie Schneider, MD, MS), P30 AG072978 (PI Ann McKee, MD), P30 AG072977 (PI Robert Vassar, PhD), P30 AG066519 (PI Joshua Grill, PhD), P30 AG062677 (PIs Brad Boeve, MD, Ronald Petersen, MD, PhD), P30 AG079280 (PI Jessica Langbaum, PhD), P30 AG062422 (PI Gil Rabinovici, MD), P30 AG066511 (PI Allan Levey, MD, PhD), P30 AG072946 (PI Linda Van Eldik, PhD), P30 AG062715 (PI Sanjay Asthana, MD, FRCP), P30 AG072973 (PI Russell Swerdlow, MD), P30 AG066506 (PIs Glenn Smith, PhD, ABPP, David Lowenstein, PhD, Ranjan Duara, MD), P30 AG066508 (PIs Stephen Strittmatter, MD, PhD, Christopher Van Dyck, MD), P30 AG066515 (PI Victor Henderson, MD, MS), P30 AG072947 (PI Suzanne Craft, PhD), P30 AG072931 (PI Henry Paulson, MD, PhD), P30 AG066546 (PIs Sudha Seshadri, MD, Gladys Maestre, MD, PhD), P30 AG086401 (PI Erik Roberson, MD, PhD), P30 AG086404 (PI Gary Rosenberg, MD), P30 AG086403 (PI Angela Jefferson, PhD), P30 AG072958 (PIs Heather Whitson, MD, Gwenn Garden, MD, PhD), P30 AG072959 (PI Jagan Pillai, MD, PhD), P30 AG092752 (Ihab Hajjar, MD, MS).

{This work was supported by Institute of Information \& Communications Technology Planning \& Evaluation (IITP) grant funded by the Korea government (MSIT) (No. RS-2020-II201373, Artificial Intelligence Graduate School Program (Hanyang University)).}
Data were provided in part by OASIS-3 (Longitudinal Multimodal Neuroimaging; principal investigators T. Benzinger, D. Marcus, and J. Morris), supported by NIH grants P30 AG066444, P50 AG00561, P30 NS09857781, P01 AG026276, P01 AG003991, R01 AG043434, UL1 TR000448, and R01 EB009352. For the OASIS-3 resource, AV-45 doses were supplied by Avid Radiopharmaceuticals, a wholly owned subsidiary of Eli Lilly. The present study used cognitive assessment data only.

\section*{Author contributions}
Conceptualization, R.S., E.-S.K., and M.K.; methodology, R.S. and E.-S.K., with contributions from M.K.; software, M.K.; formal analysis, M.K.; investigation, M.K.; data curation, M.K., with contributions from R.S.; validation, M.K.; visualization, M.K. and R.S.; writing -- original draft, R.S. and M.K.; writing -- review and editing, E.-S.K.; supervision, E.-S.K.

\section*{Declaration of interests}
The authors declare no competing interests.

\section*{Declaration of generative AI and AI-assisted technologies in manuscript preparation}
During this work, the authors used ChatGPT (OpenAI), Claude (Anthropic), and Gemini (Google) to assist with experimental planning, code development and debugging, statistical analysis, interpretation of results, data visualization, manuscript organization, and language editing. The authors reviewed and revised AI-assisted outputs and take full responsibility for the accuracy, integrity, and content of the work.

\section*{Supplemental information}
Document S1. Figures S1--S3 and Tables S1, S2, and S4.\par Table S3. Detailed benchmark and downstream evaluation results, related to Table 3 and Figures 1--4.

\clearpage
\clearpage
\section*{Tables and figure legends}
\clearpage\begin{table}[!ht]\centering\small
\caption{Dataset characteristics and participant-disjoint partitions}
\label{tab:cohort}
\resizebox{\linewidth}{!}{\begin{tabular}{lrrrr}
\toprule
\textbf{Characteristic} & \textbf{ADNI} & \textbf{NACC-MMSE} & \textbf{NACC-MoCA} & \textbf{OASIS-3}\\
\midrule
Participants & 1,598 & 21,074 & 22,040 & 580\\
Visits & 5,225 & 54,878 & 54,881 & 1,397\\
Cognitive measures & 16 & 15 & 17 & 22\\
Training set &  &  &  & \\
Participants & 1,280 & 16,872 & 17,617 & 463\\
Visits & 4,180 & 43,902 & 43,905 & 1,117\\
Validation set &  &  &  & \\
Participants & 156 & 2,089 & 2,202 & 58\\
Visits & 523 & 5,488 & 5,488 & 140\\
Test set &  &  &  & \\
Participants & 162 & 2,113 & 2,221 & 59\\
Visits & 522 & 5,488 & 5,488 & 140\\
Test visit diagnosis &  &  &  & \\
CN & 214 & 3,304 & 3,720 & 120\\
MCI & 235 & 971 & 1,002 & ---\\
IMP & --- & 1,253 & 1,267 & ---\\
Dementia & 73 & 931 & 501 & 12\\
ABN & --- & --- & --- & 20\\
\bottomrule
\end{tabular}}
\par\smallskip{\raggedright\footnotesize\textit{Notes.} IMP includes MCI in NACC; ABN includes dementia in OASIS-3. These overlapping categories should not be summed. A dash indicates an inapplicable category. ADNI, Alzheimer's Disease Neuroimaging Initiative; NACC, National Alzheimer's Coordinating Center; OASIS-3, Open Access Series of Imaging Studies-3; CN, cognitively normal; MCI, mild cognitive impairment; IMP, impairment without dementia; ABN, abnormal; MMSE, Mini-Mental State Examination; MoCA, Montreal Cognitive Assessment.\par}
\end{table}
\clearpage\begin{table}[!ht]\centering\small
\caption{Experimental design and evaluation framework}
\label{tab:design}
\begin{tabularx}{\linewidth}{p{0.19\linewidth}p{0.26\linewidth}X}
\toprule
\textbf{Component} & \textbf{Category} & \textbf{Specification}\\
\midrule
Simulated missingness & Mechanisms & MCAR, MAR, MNAR\\
 & Missingness rates & 25\%, 50\%, 75\%\\
 & Experimental settings & 36\\
Imputation methods & Sampling-based methods & DDPM, MICE (five draws per masked entry)\\
 & Single-prediction methods & ReMasker, MissForest, kNN, Mean, Median (one prediction per masked entry)\\
Evaluation metrics & Pointwise accuracy & MSE, MAE\\
 & Probabilistic accuracy & CRPS\\
 & Marginal distributional fidelity & \(W_1\)\\
 & Multivariate distributional fidelity & SWD, C2ST accuracy\\
 & Correlation structure preservation & CPE\\
Downstream statistical fidelity & Diagnostic group differences & Cohen's d\\
 & Cognitive screening proportions & Proportion of visits below MMSE and MoCA cutoffs\\
\bottomrule
\end{tabularx}
\par\smallskip{\raggedright\footnotesize\textit{Notes.} MCAR, missing completely at random; MAR, missing at random; MNAR, missing not at random; DDPM, denoising diffusion probabilistic model; MICE, multivariate imputation by chained equations; kNN, k-nearest neighbors; MSE, mean squared error; MAE, mean absolute error; CRPS, continuous ranked probability score; \(W_1\), feature-wise first-order Wasserstein distance; SWD, sliced Wasserstein distance; CPE, correlation preservation error; C2ST, classifier two-sample test; MMSE, Mini-Mental State Examination; MoCA, Montreal Cognitive Assessment.\par}
\end{table}
\clearpage\begin{table}[!ht]\centering\small
\caption{Mean method ranks across 36 experimental settings}
\label{tab:ranks}
\resizebox{\linewidth}{!}{\begin{tabular}{lrrrrrrr}
\toprule
\textbf{Method} & \textbf{MSE \(\downarrow\)} & \textbf{MAE \(\downarrow\)} & \textbf{CRPS \(\downarrow\)} & \textbf{\(W_1\) \(\downarrow\)} & \textbf{SWD \(\downarrow\)} & \textbf{CPE \(\downarrow\)} & \textbf{C2ST \(\downarrow\)*}\\
\midrule
DDPM & 5.00 & 4.58 & \textbf{1.00} & \textbf{1.00} & \textbf{1.44} & \textbf{1.61} & \textbf{1.14}\\
ReMasker & \textbf{1.06} & \textbf{1.11} & 3.11 & 3.86 & 4.22 & 4.78 & 4.97\\
MissForest & 2.25 & 2.06 & 4.06 & 4.36 & 4.50 & 3.17 & 4.00\\
MICE & 5.64 & 6.00 & 2.00 & 3.53 & 1.89 & 1.81 & 2.22\\
kNN & 2.69 & 2.83 & 4.83 & 2.25 & 2.94 & 3.64 & 2.67\\
Mean & 5.08 & 6.25 & 7.00 & 7.00 & 6.03 & 6.00 & 6.89\\
Median & 6.28 & 5.17 & 6.00 & 6.00 & 6.97 & 7.00 & 6.11\\
\bottomrule
\end{tabular}}
\par\smallskip{\raggedright\footnotesize\textit{Notes.} Lower ranks indicate better performance; bold identifies the lowest mean rank in each column. Downward arrows indicate the preferred direction of the underlying metrics. *For C2ST accuracy, lower observed accuracy indicates greater distributional similarity as accuracy approaches chance (0.5); near-chance accuracy does not establish distributional equivalence.\par}
\end{table}
\clearpage
\clearpage
\clearpage
\clearpage

\begin{thebibliography}{99}
\bibitem{jger2021} Jäger, S., Allhorn, A., and Bießmann, F. (2021). A benchmark for data imputation methods. Frontiers in Big Data 4, 693674. \url{https://doi.org/10.3389/fdata.2021.693674}

\bibitem{zhang2025} Zhang, H., Fang, L., Wu, Q., and Yu, P.S. (2025). DiffPuter: Empowering diffusion models for missing data imputation. ICLR. \url{https://proceedings.iclr.cc/paper_files/paper/2025/hash/9e2ad37b8899366767df9319efc6f4de-Abstract-Conference.html}

\bibitem{kiselica2021} Kiselica, A.M., Johnson, E., and Benge, J.F. (2021). How impaired is too impaired? Exploring futile neuropsychological test patterns as a function of dementia severity and cognitive screening scores. Journal of Neuropsychology 15, 410--427. \url{https://doi.org/10.1111/jnp.12243}

\bibitem{bellio2020} Bellio, M., Oxtoby, N.P., Walker, Z., et al.~(2020). Analyzing large Alzheimer's disease cognitive datasets: Considerations and challenges. Alzheimer's \& Dementia: Diagnosis, Assessment \& Disease Monitoring 12, e12135. \url{https://doi.org/10.1002/dad2.12135}

\bibitem{tan2017} Tan, J.-P., Li, N., Lan, X.-Y., et al.~(2017). The impact of methods to handle missing data on the estimated prevalence of dementia and mild cognitive impairment in a cross-sectional study including non-responders. Archives of Gerontology and Geriatrics 73, 43--49. \url{https://doi.org/10.1016/j.archger.2017.07.009}

\bibitem{aracri2025} Aracri, F., Bianco, M.G., Quattrone, A., and Sarica, A. (2025). Bridging the gap: Missing data imputation methods and their effect on dementia classification performance. Brain Sciences 15, 639. \url{https://doi.org/10.3390/brainsci15060639}

\bibitem{shishegar2026} Shishegar, R., Doecke, J.D., Lim, Y.Y., et al.~(2026). Harmonizing neuropsychological test data across prospective studies. Alzheimer's \& Dementia 22, e71186. \url{https://doi.org/10.1002/alz.71186}

\bibitem{little2019} Little, R.J.A., and Rubin, D.B. (2019). Statistical Analysis with Missing Data, 3rd ed.~(Wiley). \url{https://doi.org/10.1002/9781119482260}

\bibitem{vanbuuren2018} van Buuren, S. (2018). Flexible Imputation of Missing Data, 2nd ed.~(CRC Press). \url{https://www.routledge.com/Flexible-Imputation-of-Missing-Data/van-Buuren/p/book/9781032178639}

\bibitem{nf2023} Näf, J., Spohn, M.-L., Michel, L., and Meinshausen, N. (2023). Imputation scores. Annals of Applied Statistics 17, 2452--2472. \url{https://doi.org/10.1214/22-AOAS1727}

\bibitem{oberman2024} Oberman, H.I., and Vink, G. (2024). Toward a standardized evaluation of imputation methodology. Biometrical Journal 66, e2200107. \url{https://doi.org/10.1002/bimj.202200107}

\bibitem{thurow2024} Thurow, M., Dumpert, F., Ramosaj, B., and Pauly, M. (2024). Assessing the multivariate distributional accuracy of common imputation methods. Statistical Journal of the IAOS 40, 99--108. \url{https://doi.org/10.3233/SJI-230015}

\bibitem{shadbahr2023} Shadbahr, T., Roberts, M., Stanczuk, J., et al.~(2023). The impact of imputation quality on machine learning classifiers for datasets with missing values. Communications Medicine 3, 139. \url{https://doi.org/10.1038/s43856-023-00356-z}

\bibitem{rubin1987} Rubin, D.B. (1987). Multiple Imputation for Nonresponse in Surveys. Wiley. \url{https://doi.org/10.1002/9780470316696}

\bibitem{murray2018} Murray, J.S. (2018). Multiple imputation: A review of practical and theoretical findings. Statistical Science 33, 142--159. \url{https://doi.org/10.1214/18-STS644}

\bibitem{sterne2009} Sterne, J.A.C., White, I.R., Carlin, J.B., et al.~(2009). Multiple imputation for missing data in epidemiological and clinical research: potential and pitfalls. BMJ 338, b2393. \url{https://doi.org/10.1136/bmj.b2393}

\bibitem{grzesiak2025} Grzesiak, K., Muller, C., Josse, J., and Näf, J. (2025). Do we need dozens of methods for real world missing value imputation? arXiv (preprint). \url{https://arxiv.org/abs/2511.04833}

\bibitem{cohen1988} Cohen, J. (1988). Statistical Power Analysis for the Behavioral Sciences, 2nd ed.~Lawrence Erlbaum Associates.

\bibitem{meng1994} Meng, X.-L. (1994). Multiple-imputation inferences with uncongenial sources of input. Statistical Science 9, 538--558. \url{https://doi.org/10.1214/ss/1177010269}

\bibitem{ferro2014} Ferro, C.A.T. (2014). Fair scores for ensemble forecasts. Quarterly Journal of the Royal Meteorological Society 140, 1917--1923. \url{https://doi.org/10.1002/qj.2270}

\bibitem{weiner2025} Weiner, M.W., Kanoria, S., Miller, M.J., et al.~(2025). Overview of Alzheimer's Disease Neuroimaging Initiative and future clinical trials. Alzheimer's \& Dementia. \url{https://doi.org/10.1002/alz.14321}

\bibitem{beekly2007} Beekly, D.L., Ramos, E.M., Lee, W.W., et al.~(2007). The National Alzheimer's Coordinating Center (NACC) database: the Uniform Data Set. Alzheimer Disease \& Associated Disorders 21, 249--258. \url{https://doi.org/10.1097/WAD.0b013e318142774e}

\bibitem{lamontagne2019} LaMontagne, P.J., Benzinger, T.L.S., Morris, J.C., et al.~(2019). OASIS-3: Longitudinal neuroimaging, clinical, and cognitive dataset for normal aging and Alzheimer disease. medRxiv (preprint). \url{https://doi.org/10.1101/2019.12.13.19014902}

\bibitem{rubin1976} Rubin, D.B. (1976). Inference and missing data. Biometrika 63, 581--592. \url{https://doi.org/10.1093/biomet/63.3.581}

\bibitem{ho2020} Ho, J., Jain, A., and Abbeel, P. (2020). Denoising diffusion probabilistic models. Advances in Neural Information Processing Systems 33. \url{https://papers.neurips.cc/paper/2020/hash/4c5bcfec8584af0d967f1ab10179ca4b-Abstract.html}

\bibitem{du2024} Du, T., Melis, L., and Wang, T. (2024). ReMasker: Imputing tabular data with masked autoencoding. ICLR. \url{https://proceedings.iclr.cc/paper_files/paper/2024/hash/258d234a229d1612a565f9d9a63e3e80-Abstract-Conference.html}

\bibitem{vanbuuren2011} van Buuren, S., and Groothuis-Oudshoorn, K. (2011). mice: Multivariate imputation by chained equations in R. Journal of Statistical Software 45(3), 1--67. \url{https://doi.org/10.18637/jss.v045.i03}

\bibitem{stekhoven2012} Stekhoven, D.J., and Bühlmann, P. (2012). MissForest---non-parametric missing value imputation for mixed-type data. Bioinformatics 28, 112--118. \url{https://doi.org/10.1093/bioinformatics/btr597}

\bibitem{troyanskaya2001} Troyanskaya, O., Cantor, M., Sherlock, G., et al.~(2001). Missing value estimation methods for DNA microarrays. Bioinformatics 17, 520--525. \url{https://doi.org/10.1093/bioinformatics/17.6.520}

\bibitem{nichol2021} Nichol, A.Q., and Dhariwal, P. (2021). Improved denoising diffusion probabilistic models. Proceedings of the 38th International Conference on Machine Learning, PMLR 139, 8162--8171. \url{https://proceedings.mlr.press/v139/nichol21a.html}

\bibitem{song2021} Song, J., Meng, C., and Ermon, S. (2021). Denoising diffusion implicit models. ICLR. \url{https://arxiv.org/abs/2010.02502}

\bibitem{gneiting2007} Gneiting, T., and Raftery, A.E. (2007). Strictly proper scoring rules, prediction, and estimation. Journal of the American Statistical Association 102, 359--378. \url{https://doi.org/10.1198/016214506000001437}

\bibitem{villani2009} Villani, C. (2009). Optimal Transport: Old and New. Springer. \url{https://doi.org/10.1007/978-3-540-71050-9}

\bibitem{kolouri2019} Kolouri, S., Nadjahi, K., Simsekli, U., Badeau, R., and Rohde, G. (2019). Generalized sliced Wasserstein distances. Advances in Neural Information Processing Systems 32. \url{https://proceedings.neurips.cc/paper_files/paper/2019/hash/f0935e4cd5920aa6c7c996a5ee53a70f-Abstract.html}

\bibitem{lopezpaz2017} Lopez-Paz, D., and Oquab, M. (2017). Revisiting classifier two-sample tests. ICLR. \url{https://arxiv.org/abs/1610.06545}

\bibitem{tsoi2015} Tsoi, K.K.F., Chan, J.Y.C., Hirai, H.W., Wong, S.Y.S., and Kwok, T.C.Y. (2015). Cognitive tests to detect dementia: a systematic review and meta-analysis. JAMA Internal Medicine. \url{https://jamanetwork.com/journals/jamainternalmedicine/fullarticle/2301149}

\bibitem{nasreddine2005} Nasreddine, Z.S., Phillips, N.A., Bédirian, V., et al.~(2005). The Montreal Cognitive Assessment, MoCA: a brief screening tool for mild cognitive impairment. Journal of the American Geriatrics Society 53, 695--699. \url{https://doi.org/10.1111/j.1532-5415.2005.53221.x}

\bibitem{carson2018} Carson, N., Leach, L., and Murphy, K.J. (2018). A re-examination of Montreal Cognitive Assessment (MoCA) cutoff scores. International Journal of Geriatric Psychiatry 33, 379--388. \url{https://doi.org/10.1002/gps.4756}

\bibitem{youden1950} Youden, W.J. (1950). Index for rating diagnostic tests. Cancer 3, 32--35. \url{https://pubmed.ncbi.nlm.nih.gov/15405679/}

\end{thebibliography}
\end{document}